\documentclass[10pt,twocolumn,letterpaper]{article}

\usepackage[pagenumbers]{cvpr} 
\usepackage{multirow}
\usepackage{graphicx}
\usepackage[table]{xcolor}
\usepackage{tabularx}
\usepackage{makecell}

\usepackage{cuted} 

\usepackage{currfile} 

\usepackage{caption} 
\definecolor{cvprblue}{rgb}{0.21,0.49,0.74}
\usepackage[pagebackref,breaklinks,colorlinks,allcolors=cvprblue]{hyperref}
\def\confName{CVPR}
\def\confYear{2027}

\title{MERA: Learning to Remember and Respond in Streaming Video}

\author{
Zixuan Zou\textsuperscript{1,*} \quad Xinyan Liu\textsuperscript{2,*} \quad Weidong Chen\textsuperscript{1,\textdagger}\\
Dexiang Hong\textsuperscript{1} \quad Hantao Yao\textsuperscript{1} \quad Zhendong Mao\textsuperscript{1}\\
\textsuperscript{1}University of Science and Technology of China\\
\textsuperscript{2}Harbin Institute of Technology
}

\begin{document}
\maketitle
\iftoggle{cvprfinal}{%
\begingroup
\renewcommand{\thefootnote}{\fnsymbol{footnote}}
\footnotetext[1]{Equal contribution.}
\footnotetext[2]{Corresponding author.}
\endgroup
}{}

\begin{abstract}
Proactive video answering requires an assistant to monitor a video stream and respond when sufficient evidence becomes available. This demands preserving temporally dispersed evidence within bounded memory and distinguishing new answerable events from those already reported. Existing methods may compress historical observations by similarity, which can discard answer-relevant details, or decide when to answer without tracking answer history, which can lead to repeated responses. We propose Memory-guided Evidence-aware Response Activation (MERA), which combines answer-supervised visual memory compression with a question-conditioned gate. The compressor keeps recent features intact and learns adjacent-pair selection and residual fusion for older features through reference-answer supervision with a frozen backbone. The gate uses visual memory, the question, and timestamped answer history to decide whether to respond. It is adapted with LoRA. The same backbone generates answers with LoRA disabled and previous answers omitted. With bounded visual memory, MERA achieves state-of-the-art results on ProactiveVideoQA and OVO-Bench's Forward Active Responding tasks, obtaining an average PAUC of 51.05 at $\omega=0.5$ and a FAR score of 58.24, respectively. Gate adaptation reduces generated responses by 70.2\% and total inference time by 32.8\% relative to the unadapted gate.\footnote{Code will be released in the final version of the paper.}
\end{abstract}
    
\section{Introduction}
\begin{figure*}[!h]
    \centering
    \includegraphics[width=\textwidth]{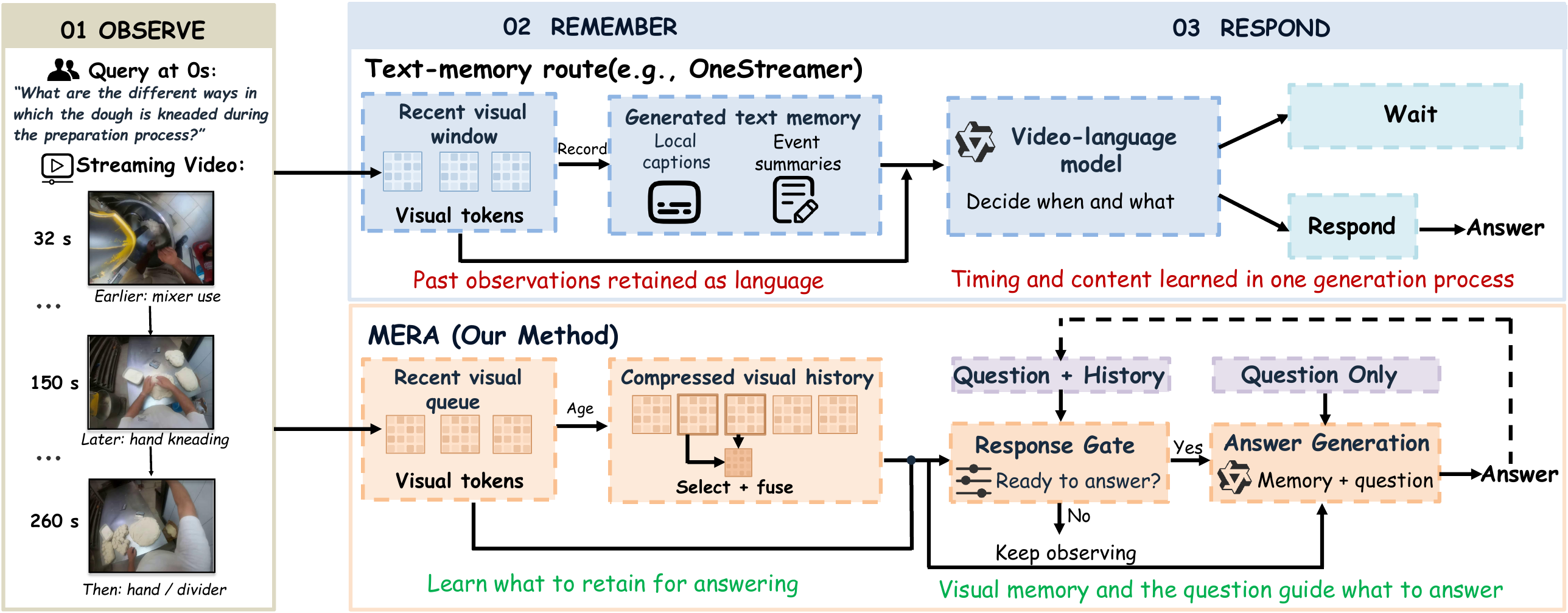}
    \caption{Comparison with a text-memory approach, illustrated by
OneStreamer~\cite{zeng2026onestreamer}, which retains generated captions and summaries and jointly models response timing and content. MERA learns to compress historical visual features and separates response gating from answer generation. Answer history informs the gate, while answer generation uses visual memory and the question.}
    \label{fig:intro_comparison}
\end{figure*}

Video-language assistants support procedural guidance and interaction through visual instructions~\cite{fu2025vispeak,bhattacharyya2025can,bandyopadhyay2025yeti}. In a live video, a user may ask about an event that has yet to happen and expect the assistant to keep watching without another prompt~\cite{chen2024videollm,wang2025videollm}. Proactive video answering requires the assistant to decide when to respond and what to answer using only the video observed so far. The request can remain active after the first answer. An assistant monitoring a scene may need to report each new incident. Responses should arrive when the evidence supports them and the information is still useful. Answering too early risks an unsupported conclusion, while waiting too long can make a correct answer unhelpful~\cite{wang2025proactivevideoqa,yu2025temporally,du2026liveprobench}.

Existing methods address response control through two broad routes. One learns timing within the video-language sequence. VideoLLM-online uses streaming language modeling to learn when to generate, MMDuet predicts informativeness and query relevance, and MMDuet2 trains multi-turn response behavior through reinforcement learning~\cite{chen2024videollm,wang2025videollm,wang2026mmduet2}. The other separates response activation from answer generation. Dispider separates perception, decision, and generation, while Em-Garde uses query-conditioned visual matching to trigger responses~\cite{qian2025dispider,zheng2026garde}. Readiness-aware approaches assess whether the accumulated evidence supports an answer~\cite{azad2026streamready,ben2026have}.

Streaming methods also differ in how they retain historical evidence. Visual-memory approaches merge similar features or remove redundant tokens, as in MA-LMM and TimeChat-Online~\cite{he2024ma,yao2025timechat}. Text-memory approaches retain model-generated descriptions. For example, OneStreamer complements recent visual tokens with timestamped captions and summaries of completed events~\cite{zeng2026onestreamer}. These memory choices can be combined with different response mechanisms. StreamOV and R3-Streaming, for example, incorporate both memory and response control~\cite{xie2026streamov,liu2026efficient}.

Evidence retention and response control are closely related in a continuing request. Evidence needed for an answer may span distant observations, with its significance becoming clear only later~\cite{zhang2025avila,shi2026river}. Reporting a pickup and its source, for example, requires both the unfolding action and an earlier view of the object. Retaining all tokens incurs growing costs~\cite{tang2026streamingeval}, while windowing can discard that earlier view and similarity-based compression can merge away essential details. The memory must preserve the distinctions needed for answering within a fixed budget. Meanwhile, a reaching hand may not yet confirm a pickup. Continued holding after a report adds little, whereas another pickup warrants a new report. Relevance and readiness alone do not establish whether information has already been reported. The assistant must distinguish insufficient evidence, an already-reported event, and a new occurrence using compressed observations and prior responses.

We introduce Memory-guided Evidence-aware Response Activation (MERA), which combines answer-supervised visual memory compression with a question-conditioned gate (Fig.~\ref{fig:intro_comparison}). The compressor preserves recent visual features intact and compresses older features into a fixed-capacity historical bank. A learned selector identifies adjacent feature pairs to merge, while a residual fusion module determines their relative contributions. Both modules are trained through a frozen backbone with reference-answer supervision, so the answering loss guides which visual evidence to preserve. Recent observations retain the detail of an unfolding action, while compressed historical features provide its earlier context.

The gate evaluates visual memory, the question, and timestamped answer history at scheduled checkpoints to decide whether the accumulated evidence warrants a new response. It is trained with event-level supervision through LoRA adaptation while the backbone and compressor remain frozen~\cite{hu2022lora}. When the gate activates, the same backbone generates an answer with LoRA disabled. Previous answers inform the gate and are omitted from answer generation. Each new answer is timestamped and appended to the history, allowing subsequent gating decisions to account for what has already been reported as observation continues.

Our main contributions are:
\begin{itemize}
    \item We introduce answer-supervised visual memory compression for streaming video. Reference-answer supervision guides adjacent-pair selection and count-prior residual fusion, training the compressor to retain historical evidence needed for answering.

    \item We develop a question-conditioned gate that uses the question, visual memory, and timestamped prior answers to decide whether a new report is warranted. Gate-only LoRA adaptation separates response timing from answer generation on the same frozen backbone.

    \item MERA achieves state-of-the-art performance on ProactiveVideoQA and OVO-Bench's Forward Active Responding tasks, with an average PAUC of 51.05 at $\omega=0.5$ and a FAR score of 58.24, exceeding the best baseline scores by 3.49 and 1.34 points, respectively. On PVQA EGO, MERA gains 2.05 PAUC points over the strongest baseline while reducing total inference time by 86.3\%.
\end{itemize}


\section{Related Work}
\label{sec:related_work}

\subsection{Proactive Video Question Answering}

Video captioning studies factual descriptions with emotional cues~\cite{ye2024dual,ye2025multi} and viewers' subjective reactions~\cite{chen2026subjective}. Caption coherence also guides video summarization~\cite{ye2025improving}.

Proactive video question answering requires a model to monitor incoming video and initiate responses using the observations available so far. VideoLLM-online~\cite{chen2024videollm} introduces streaming language modeling with a Streaming EOS objective to learn when to respond. MMDuet~\cite{wang2025videollm} interleaves video and text and predicts informativeness and query relevance. Extending proactive interaction to repeated responses, MMDuet2~\cite{wang2026mmduet2} uses reinforcement learning to account for answer quality, repetition, and responses outside valid intervals. AViLA~\cite{zhang2025avila} addresses evidence retention across the gap between query arrival and answer availability. StreamingBench, OVO-Bench, and ProactiveVideoQA evaluate complementary aspects of online understanding and proactive responses~\cite{lin2026streamingbench,niu2025ovo,wang2025proactivevideoqa}. In repeated answering, the model must retain evidence across observations and determine whether each new response is warranted by the video and prior reports.

\subsection{Response Timing}

Response timing methods differ in their activation signals and decision process design. Dispider~\cite{qian2025dispider} decouples perception, decision, and generation for asynchronous execution. StreamBridge~\cite{wang2026streambridge} uses a lightweight activation model to turn offline video models into streaming assistants, while Em-Garde~\cite{zheng2026garde} matches query-conditioned visual proposals against incoming video embeddings. Within the answering model, StreamReady~\cite{azad2026streamready} introduces a learnable readiness token and prediction head alongside historical question-answer context, and Have I Seen Enough?~\cite{ben2026have} examines evidence readiness in frozen video-language models. Temporal transitions are also studied in surgical phase recognition with hierarchical text guidance~\cite{deng2026htt}. Other methods address temporal consistency and computation scheduling. STRIDE~\cite{kim2026stride} denoises activation sequences within a sliding window, StreamMind~\cite{ding2025streammind} uses event-gated invocation, and Foresight~\cite{neupane2026foresight} plans future checks and sampling. MERA uses timestamped answer history alongside the question and compressed visual evidence to judge whether another report is warranted.

\subsection{Streaming Memory and Visual Compression}

Visual-memory methods retain historical observations by merging or removing features. MA-LMM~\cite{he2024ma} bounds its memory banks by averaging similar adjacent features, Flash-VStream~\cite{zhang2025flash} combines context synopsis and detail augmentation memories, and TimeChat-Online~\cite{yao2025timechat} drops temporally redundant visual tokens. LiveStarPro~\cite{yang2026livestarpro} organizes historical evidence in a tree-structured memory. FoveaTree~\cite{meng2026foveatree} studies query-guided visual token pruning with information-density trees. Textual memory provides another representation. OneStreamer~\cite{zeng2026onestreamer} complements recent visual observations with timestamped local-detail captions and summaries of completed events. It jointly learns evidence recording and task response through a shared proactive generation process. Memory and response control are combined in StreamOV~\cite{xie2026streamov}, which pairs audiovisual memory with a hidden-state-driven trigger, and R3-Streaming~\cite{liu2026efficient}, which cascades memory compression, readiness assessment, and model routing. MERA extends MA-LMM's adjacent-pair organization with answer-supervised pair selection and count-prior residual fusion to retain historical evidence needed for answering, while keeping recent features intact.


\section{Method}
\label{sec:framework}

\begin{figure*}[!h]
    \centering
    \includegraphics[width=\textwidth]{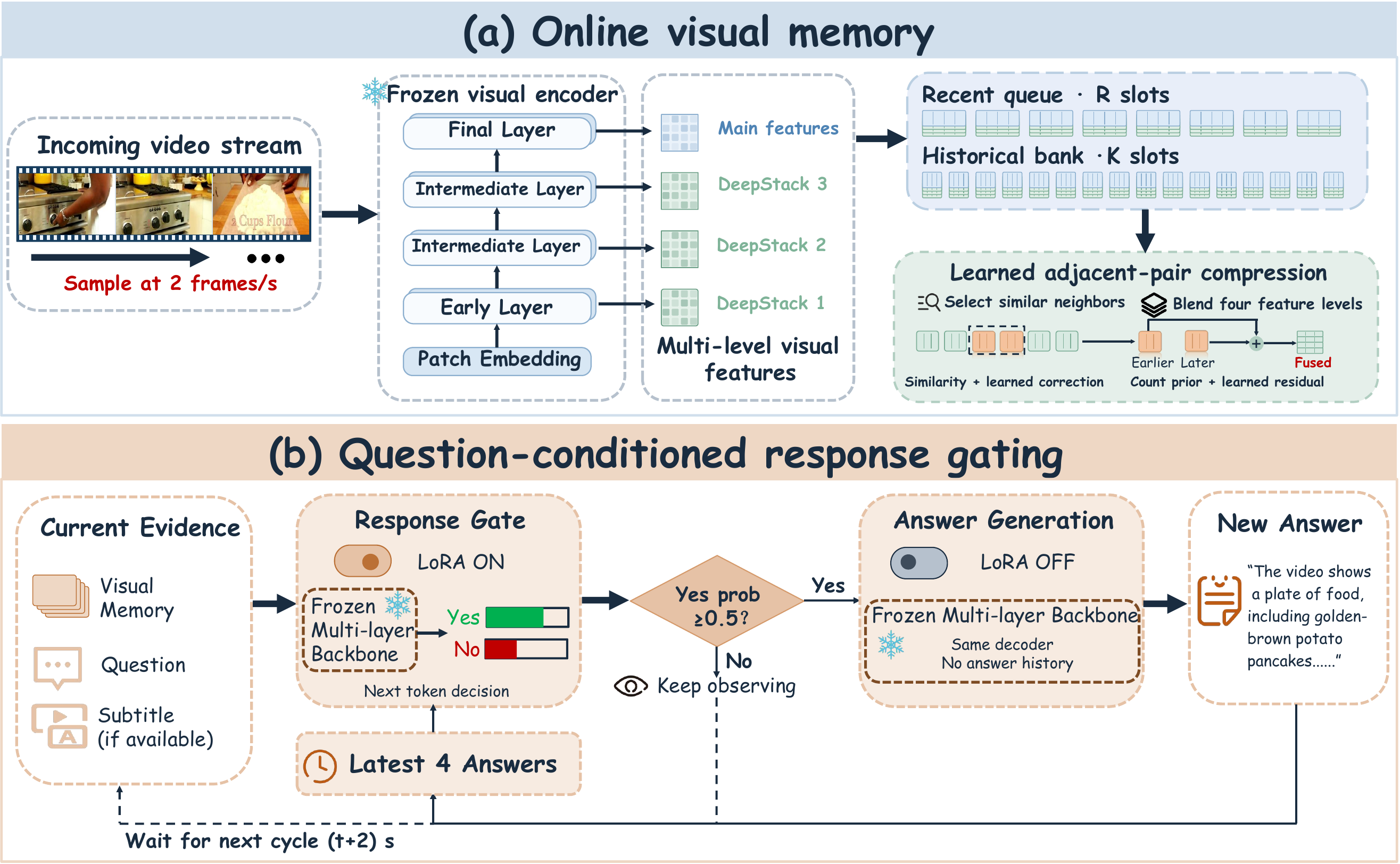}
    \caption{Overview of our framework. (a) A bounded visual memory preserves recent observations and compresses older features through learned pair selection and fusion across feature levels. (b) A question-conditioned gate uses current evidence and answer history to trigger responses. Gate inference enables LoRA, while answer generation uses the same frozen backbone with LoRA disabled and answer history omitted.}
    \label{fig:example}
\end{figure*}

\subsection{Overview}

Given a video stream $V$ and a question $q$ issued at time $t_q$, MERA continuously observes the stream and reports new relevant information without further user prompts. At time $t\geq t_q$, it uses only the observed prefix $V_{\leq t}$ and earlier timestamped answers. Observation continues after each response, allowing the same question to receive multiple answers as relevant events unfold.

MERA combines an answer-supervised visual memory compressor with a question-conditioned gate (Fig.~\ref{fig:example}). The compressor preserves recent observations and merges older features within a fixed memory budget. At scheduled checkpoints, the gate uses this memory, the question, and answer history to decide whether to respond. When activated, the frozen backbone generates an answer from the memory and question, and the answer is then timestamped and added to the history. The compressor and gate are trained in two stages with the backbone frozen throughout.

\subsection{Answer-supervised visual memory compression}
\label{sec:memory_compression}

A recent queue retains $R$ uncompressed temporal blocks, while a historical bank stores at most $K$ older blocks. Each incoming block encodes two consecutive sampled frames into $N$ spatial tokens, yielding one block per second at 2 fps. The visual sequence is bounded by $(K+R)N$ tokens. Recent features preserve the detail of an unfolding action, while the historical bank carries earlier observations that may be needed to interpret it. As new observations arrive, blocks leaving the recent queue enter the historical bank. When the bank exceeds capacity, we merge adjacent historical features following the organization of MA-LMM~\cite{he2024ma}. Each merge reduces the bank by one slot, keeping its capacity fixed as the stream grows.

Compression requires deciding which pair to merge and how much each feature should contribute. Cosine similarity provides a starting point for selection, but visually similar observations can differ in details needed for an answer. We learn pair selection and fusion from reference-answer supervision, so the compression objective reflects the information needed by the answering backbone.

\paragraph{Learned pair selection.}
At each spatial position $p$, let $\mathbf{h}_{i,p}$ denote the main visual feature in historical slot $i$. Each feature also carries a coverage count, recording how many original blocks it represents, and a source time interval. A newly admitted feature has count one and inherits the observation interval of its source block. For adjacent slots $(i,i+1)$, we form a pair descriptor $\mathbf{x}_{i,p}$ by concatenating their projected, layer-normalized features, projected feature difference, log coverage counts, and source durations $s$ (in seconds) transformed as $\log(1+s)$. These inputs describe both visual content and the extent of earlier compression. A selector MLP $\rho_\theta$ adjusts their cosine similarity:
\begin{equation}
\begin{aligned}
\gamma_{i,p}
&=\cos(\mathbf{h}_{i,p},\mathbf{h}_{i+1,p})
 +\rho_\theta(\mathbf{x}_{i,p}),\\
i_p^*&=\operatorname*{arg\,max}_{1\leq i<m}\gamma_{i,p},
\end{aligned}
\label{eq:memory_pair}
\end{equation}
where $m$ is the current number of historical slots. Pair selection is performed independently at each spatial position, allowing different regions to merge different temporal pairs. The selector starts from cosine similarity through a zero-initialized output layer. Training uses a straight-through softmax relaxation: the forward pass selects one pair, while the backward pass uses soft selection probabilities to train the scoring network for adjacent-pair selection.

\paragraph{Count-prior residual fusion.}
Let $\mathbf{a}$ and $\mathbf{b}$ be the selected features, with coverage counts $n_a$ and $n_b$. Repeated merging can produce features that represent different numbers of original observations. The count prior accounts for this difference, while a learned residual adjusts their contributions according to content. A fusion MLP predicts a scalar residual $\delta_\theta$ from the selected pair descriptor, sharing the feature projection with the selector but using a separate output head. We compute:

\begin{equation}
\begin{aligned}
\alpha&=\sigma\!\left(\log\frac{n_a}{n_b}+\delta_\theta\right),\\
\widetilde{\mathbf{h}}&=\alpha\mathbf{a}+(1-\alpha)\mathbf{b},
\end{aligned}
\label{eq:memory_fusion}
\end{equation}
where $\sigma$ is the sigmoid function. A zero-initialized fusion output gives $\alpha=n_a/(n_a+n_b)$, so learning begins with count-weighted averaging and adjusts the weight according to visual content. The merged feature replaces the pair, its coverage count is summed, and its source interval spans both inputs. Other slots retain their order.

The main features determine the selected pair and fusion weight, which are shared across the three DeepStack feature levels to preserve correspondence. At every level, historical features precede recent features, with temporal labels indicating their source intervals or observation times. Compression depends on visual features and memory metadata and is independent of the question at inference.

\subsection{Question-conditioned gate}
\label{sec:response_gate}

At each checkpoint $t$, the gate uses compressed visual memory $\mathcal{M}_t$, question $q$, and timestamped answer history $\mathcal{H}_{<t}$ to decide whether another response is warranted. The history helps distinguish an event that remains visible after being reported from a later occurrence that calls for a new answer to the same question as observation continues.

The gate prompt requests a Yes/No decision on whether the evidence supports a new relevant event, a state change, a repeated occurrence, or a correction to an earlier report. From the next-token logits $z_t^Y$ and $z_t^N$ for Yes and No, we compute the activation probability and gate decision:

\begin{equation}
 p_t^Y=\sigma(z_t^Y-z_t^N),\qquad
 g_t=\mathbb{I}[p_t^Y\geq\tau],
 \label{eq:gate_decision}
\end{equation}
where $p_t^Y$ is the response activation probability normalized over the two decision tokens, $\tau$ is the decision threshold, and $\mathbb{I}$ is the indicator function.

If $g_t=0$, observation continues until the next checkpoint. Otherwise, the same frozen backbone generates an answer from $\mathcal{M}_t$ and $q$. LoRA is enabled only for gating, and previous answers are omitted from answer generation. Each non-empty answer is timestamped and appended to the gate's history. When available, subtitles observed up to the checkpoint are included in both gating and answer generation. Checking intervals, history limits, and decoding settings are given in Sec.~\ref{sec:implementation_details}.

\subsection{Training}
\label{sec:method_training}

\paragraph{Answer-supervised memory learning.}
We first train the memory compressor while keeping the visual encoder and answering backbone frozen. Let $\theta$ denote the compression parameters, $\phi$ the frozen backbone parameters, and $y=(y_1,\ldots,y_J)$ a reference answer of $J$ tokens. The memory objective is:

\begin{equation}
 \mathcal{L}_{\mathrm{mem}}=-\frac{1}{J}\sum_{j=1}^{J}
 \log p_\phi\!\left(y_j\mid y_{<j},q,
 \mathcal{M}_\theta(V_{\leq t})\right),
 \label{eq:memory_loss}
\end{equation}
where $\mathcal{M}_\theta(V_{\leq t})$ is the packed visual memory and $y_{<j}$ is the reference answer prefix. Gradients pass through the frozen backbone to update the shared projection, selector, and fusion MLPs. The answer loss supervises the effects of compression on answering, without requiring labels for individual merge decisions. We backpropagate through the final $B=32$ temporal blocks of recursive memory updates and detach earlier states. Although the question and reference answer define the training loss, the compressor itself receives only visual features and metadata, so the same memory can support different questions.

\paragraph{Gate-only adaptation.}
We then freeze the trained compressor and optimize only the gate LoRA parameters $\psi$. The three supervision categories are \texttt{first\_event} for an initial answer without prior responses, \texttt{next\_event} for reporting new information after an earlier answer, and \texttt{wait} for continued observation without a response. The first two categories receive Yes targets, and \texttt{wait} receives No. Waiting states include observations before the first answer, continued observations after an answer, and states requiring suppression of repeated reports. For target $c_t\in\{Y,N\}$, we minimize
\begin{equation}
 \mathcal{L}_{\mathrm{gate}}
 =-w_{k_t}\log p_{\phi,\psi}
 (c_t\mid\mathcal{M}_t,q,\mathcal{H}_{<t}),
 \label{eq:gate_loss}
\end{equation}
where $p_{\phi,\psi}$ is the normalized Yes/No distribution, $k_t$ is the supervision category at time $t$, and $w_{k_t}$ is its loss weight. Positive states with prior answers supervise when to respond again, while waiting states supervise continued observation. The compressor remains frozen during gate adaptation. At inference, model-generated answers replace teacher histories, and LoRA is enabled only for gating.

\section{Experiment}

\begin{table*}[!t]
\centering
\caption{
Performance comparison of ProactiveVideoQA.
\textbf{PAUC scores} at $\omega = 0.0$, $0.5$, and $1.0$.
\textbf{Avg. } is the macro-average over the four tasks at $\omega = 0.5$.
\textbf{Best} and \underline{second-best} performances are highlighted. Yellow shading marks MERA.
}
\label{tab:benchmarks_thresholds}
\renewcommand{\arraystretch}{1.15}
\setlength{\tabcolsep}{3pt}
\resizebox{\textwidth}{!}{%
\begin{tabular}{@{}l|c|ccc|ccc|ccc|ccc|c@{}}
\toprule
\multirow{2}{*}{\textbf{Method}}
& \multirow{2}{*}{\textbf{Size}}
& \multicolumn{3}{c|}{\textbf{WEB}}
& \multicolumn{3}{c|}{\textbf{EGO}}
& \multicolumn{3}{c|}{\textbf{TV}}
& \multicolumn{3}{c|}{\textbf{VAD}}
& \multirow{2}{*}{\textbf{Avg.}} \\

\cmidrule(lr){3-5}
\cmidrule(lr){6-8}
\cmidrule(lr){9-11}
\cmidrule(lr){12-14}

& & 0.0 & 0.5 & 1.0
& 0.0 & 0.5 & 1.0
& 0.0 & 0.5 & 1.0
& 0.0 & 0.5 & 1.0
& \\
\midrule

Video-LLM-Online~\cite{chen2024videollm}
& 7B
& 25.90 & 25.90 & 25.90
& 25.00 & 25.00 & 25.10
& 17.80 & 18.30 & 18.80
& 25.00 & 25.00 & 25.00
& 23.55 \\

MMDuet~\cite{wang2025videollm}
& 7B
& 37.20 & 38.90 & 40.70
& 44.00 & 46.00 & 47.90
& 20.70 & 21.10 & 21.60
& 26.40 & 27.40 & 28.50
& 33.35 \\

MMDuet + rm.ass.turns~\cite{wang2025videollm}
& 7B
& 41.40 & 43.50 & 45.60
& 49.40 & 52.20 & 55.00
& 28.20 & 32.60 & 37.10
& \textbf{38.50} & \textbf{42.50} & \textbf{46.50}
& 42.70 \\

Qwen3-VL~\cite{bai2025qwen3}
& 4B
& 38.50 & 42.40 & 46.30
& 25.00 & 25.00 & 25.00
& 37.80 & 40.40 & 43.10
& 28.70 & 29.60 & 30.40
& 34.35 \\

MMDuet2~\cite{wang2026mmduet2}
& 3B
& - & 53.30 & -
& - & 33.60 & -
& - & 43.40 & -
& - & 28.90 & -
& 39.80 \\

EM-Garde~\cite{zheng2026garde}
& 7B+2B
& - & 44.30 & -
& - & 52.30 & -
& - & - & -
& - & 27.40 & -
& --- \\

VideoChat3~\cite{li2026videochat3}
& 4B
& 36.00 & 39.60 & 43.30
& 30.30 & 32.30 & 34.20
& 35.20 & 39.60 & 44.00
& 34.10 & 38.90 & 43.70
& 37.60 \\

MOSS-VL-Realtime~\cite{wang2026moss}
& 11.3B
& - & \textbf{55.40} & -
& - & 47.80 & -
& - & \underline{50.20} & -
& - & 35.30 & -
& 47.18 \\

AURA~\cite{lu2026aura}
& 8B
& 34.70 & 40.30 & 45.80
& 25.80 & 26.00 & 26.30
& 29.10 & 31.30 & 33.50
& 23.40 & 25.60 & 27.80
& 30.80 \\

OneStreamer~\cite{zeng2026onestreamer}
& 4B
& \underline{42.94} & 50.40 & \underline{57.69}
& \underline{50.83} & \underline{54.84} & \underline{59.42}
& \underline{38.98} & 44.73 & \underline{51.43}
& \underline{36.12} & 40.26 & 44.39
& \underline{47.56} \\

\midrule
\rowcolor[HTML]{FFF2B3}
\textbf{MERA (Ours)}
& 8B
& \textbf{44.30} & \underline{53.33} & \textbf{62.36}
& \textbf{51.26} & \textbf{56.89} & \textbf{62.52}
& \textbf{45.34} & \textbf{53.57} & \textbf{61.97}
& 35.46 & \underline{40.39} & \underline{45.33}
& \textbf{51.05} \\

\bottomrule
\end{tabular}%
}
\end{table*}

\subsection{Benchmarks for Evaluation}
\label{sec:benchmarks}


We evaluate MERA on ProactiveVideoQA~\cite{wang2025proactivevideoqa} and OVO-Bench’s Forward Active Responding tasks~\cite{niu2025ovo}. ProactiveVideoQA (PVQA) assesses open-ended, multi-turn answering across web (WEB), egocentric (EGO), TV, and surveillance (VAD) videos. We report \textbf{Proactive Area Under the Curve (PAUC)}, which integrates cumulative answer quality over each reference response window. The parameter $\omega$ controls the timing penalty, with larger values reducing the penalty for later responses. We evaluate $\omega\in\{0.0,0.5,1.0\}$, using $\omega=0.5$ for main comparisons and ablations. The average is the unweighted mean across the four subsets. This benchmark evaluates answers produced throughout a stream, including successive responses to a continuing question. OVO-Bench evaluates Forward Active Responding (FAR) through Repetition Event Count (REC), Sequential Steps Recognition (SSR), and Clues Reveal Responding (CRR), covering 172 samples. We report \textbf{accuracy} at the official checkpoints and the macro-average as the FAR score. These tasks complement PVQA by evaluating responses to repeated events, procedural progress, and the arrival of decisive clues.

\subsection{Implementation Details}
\label{sec:implementation_details}

\paragraph{Backbone and memory training.}
We use Qwen3-VL-8B-Instruct as the frozen backbone. Videos are sampled at 2 fps, with frames resized to a maximum side length of 448 pixels. We use $K=16$ historical and $R=8$ recent slots on PVQA, and $K=24$ historical and $R=12$ recent slots on OVO-Bench. We train the shared 32-dimensional projection and the selector and fusion MLPs (64 hidden units each) on all EgoExoLearn~\cite{huang2024egoexolearn} video question-answer pairs. Memory training runs for 10 epochs at a learning rate of $10^{-4}$. Training and inference use two NVIDIA A800 GPUs.
\paragraph{Gate supervision.}
We train the gate on 650 videos spanning MAGQA~\cite{wang2025videollm}, Ego-TimeQA~\cite{di2024grounded}, LLaVA-Video~\cite{zhang2024llava}, and TVQA~\cite{lei2018tvqa}, yielding 2,547 decision states. Supervision includes \texttt{first\_event} and \texttt{next\_event} states with Yes targets, and \texttt{wait} states with No targets. Training uses up to four teacher answers and two-second checkpoints. Training excludes episodes overlapping PVQA.

\paragraph{Optimization.}
With the backbone and compressor frozen, we optimize only the gate's rank-8 LoRA parameters for 400 steps using AdamW at a learning rate of $2\times10^{-6}$. We set loss weights for \texttt{first\_event}, \texttt{next\_event}, and \texttt{wait} to $0.2$, $0.2$, and $0.6$, respectively.

\paragraph{Inference.}
On PVQA, the gate checks every two seconds from two seconds onward, including the video end, with threshold $0.5$. It replaces teacher histories with the latest four model-generated answers, each truncated to 96 tokens. Only TV subtitles that have arrived are included. Answer generation disables LoRA and omits answer history, using bfloat16 and greedy decoding capped at 96 new tokens. On OVO-Bench, we answer only at official checkpoints.

\begin{table}[!t]
    \centering
    \caption{Performance comparison of OVO-Bench's FAR tasks. \textbf{FAR} is the macro-average over the three tasks.}
    \label{tab:performance_comparison}

    \renewcommand{\arraystretch}{1.2}
    \setlength{\tabcolsep}{3pt}
    \small

    \begin{tabularx}{
        \linewidth
    }{
        l
        *{5}{>{\centering\arraybackslash}X}
    }
        \toprule

        \textbf{Method}
            & \textbf{Size}
            & \textbf{REC}
            & \textbf{SSR}
            & \textbf{CRR}
            & \textbf{FAR} \\

        \midrule

        Video-LLM-Online~\cite{chen2024videollm}
            & 7B & 11.20 & 44.47 & 38.80 & 31.49 \\

        StreamForest~\cite{zeng2026streamforest}
            & 7B & 32.81 & \underline{70.59} & 57.08 & 53.49 \\

        Dispider~\cite{qian2025dispider}
            & 8B & 18.05 & 37.36 & 48.75 & 34.72 \\

        TimeChat-Online~\cite{yao2025timechat}
            & 7B & 31.60 & 38.50 & 40.00 & 36.70 \\

        Flash-VStream~\cite{zhang2025flash}
            & 7B & 8.02 & 67.25 & 60.00 & 45.09 \\

        ViSpeak~\cite{fu2025vispeak}
            & 7B & 33.81 & 68.52 & 60.42 & 54.25 \\

        StreamBridge~\cite{wang2026streambridge}
            & 7B & 20.51 & 66.89 & 60.41 & 49.27 \\

        VST~\cite{guan2026video}
            & 7B & 33.0 & 66.90 & \underline{62.10} & 54.00 \\

        OneStreamer~\cite{zeng2026onestreamer}
            & 4B
            & \underline{35.50}
            & \textbf{78.50}
            & 56.70
            & \underline{56.90} \\

        \midrule

        \rowcolor[HTML]{FFF2B3}
        \textbf{MERA (Ours)}
            & 8B
            & \textbf{36.96}
            & 70.27
            & \textbf{67.50}
            & \textbf{58.24} \\

        \bottomrule
    \end{tabularx}

\end{table}

\subsection{Main Results}
\label{sec:main_results}

\begin{figure*}[!h]
    \centering
    \includegraphics[width=\textwidth]{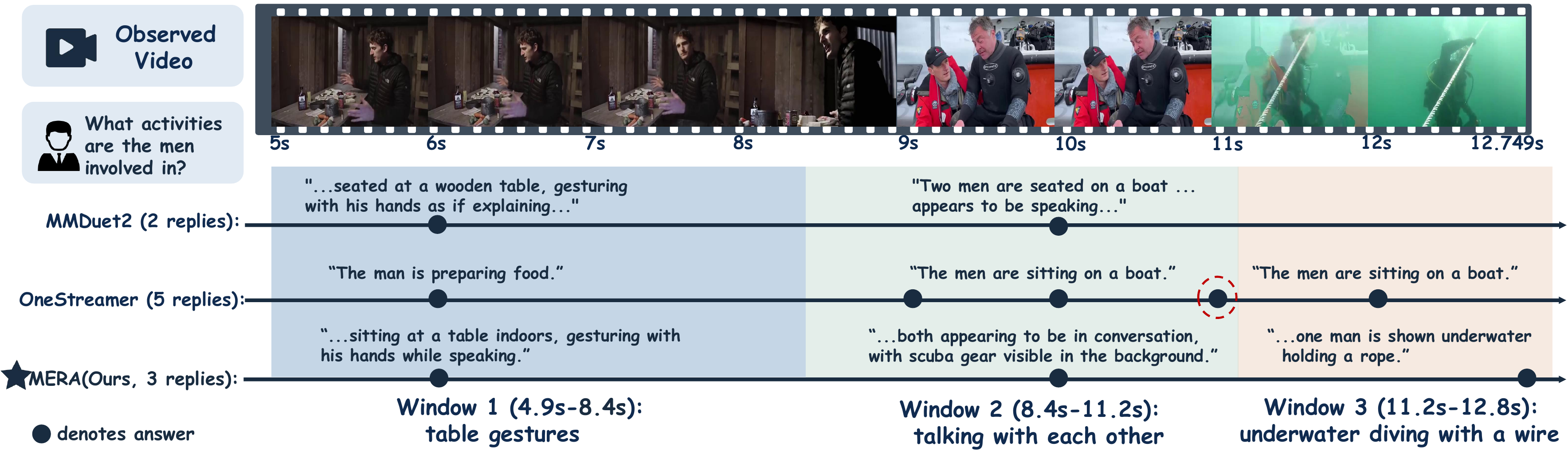}
    \caption{Qualitative comparison over three video windows. MMDuet2~\cite{wang2026mmduet2} misses the final underwater activity, while OneStreamer~\cite{zeng2026onestreamer} repeats boat-related replies in Window 2 and after the scene shifts underwater. MERA tracks the changing scene and provides distinct responses.}
    \label{fig:visual}
\end{figure*}

On PVQA, MERA achieves the highest average PAUC of 51.05 at $\omega=0.5$, exceeding OneStreamer by 3.49 points (Table~\ref{tab:benchmarks_thresholds}). The largest gain is on TV, where MERA scores 53.57 versus OneStreamer's 44.73, an improvement of 8.84 points. On EGO, it ranks first at 56.89, 2.05 points above OneStreamer, and obtains the second-highest WEB score of 53.33. The lead on EGO and TV holds across all three $\omega$ values. MERA ranks first on WEB at $\omega=0.0$ and $1.0$. 

Figure~\ref{fig:visual} follows a standing question across three windows showing table gestures, conversation on a boat, and underwater diving. MMDuet2 produces two replies covering the first two windows but misses the underwater activity. OneStreamer generates five replies, including repeated descriptions of sitting on a boat in Window 2 and after transitioning underwater. More responses do not ensure coverage of new activities. MERA produces three replies, one in each window, describing the gestures, conversation, and a man holding a rope underwater. Its final reply updates the description to match the new scene, covering the last window without repeating the boat-related answer.

On OVO-Bench, MERA obtains the highest FAR score of 58.24, exceeding OneStreamer by 1.34 points (Table~\ref{tab:performance_comparison}). It ranks first on REC and CRR, with accuracies of 36.96 and 67.50. The largest margin is on CRR, where MERA surpasses the strongest baseline, VST, by 5.40 points in recognizing when decisive clues become available. REC accuracy improves by 1.46 points over OneStreamer, while SSR accuracy reaches 70.27. The CRR result suggests that MERA better distinguishes an answerable video prefix from one that still lacks decisive evidence.

\subsection{Ablation Study}
\label{sec:ablation}

\begin{table}[!t]
    \centering
    \caption{Ablations on ProactiveVideoQA. $^{*}$Gate SFT trades slightly lower PAUC for faster inference (Table~\ref{tab:gate_response_analysis}).}
    \label{tab:ablation_pvqa}

    \renewcommand{\arraystretch}{1.15}
    \setlength{\tabcolsep}{2.5pt}
    \small

    \begin{tabular}{lccccc}
        \toprule

        \textbf{Method}
            & \textbf{WEB}
            & \textbf{EGO}
            & \textbf{TV}
            & \textbf{VAD}
            & \textbf{Avg.} \\

        \midrule
        
        \rowcolor[HTML]{FFF2B3}
        \textbf{MERA}
            & 53.33
            & 56.89
            & 53.57
            & 40.39
            & 51.05 \\

        \midrule

        \multicolumn{6}{l}{\textit{Visual memory}} \\

        w/o learned compression
            & 50.37
            & 51.25
            & 52.11
            & 39.96
            & 48.42 \\

        w/o compressed history
            & 49.93
            & 47.42
            & 50.38
            & 37.16
            & 46.22 \\

        \midrule

        \multicolumn{6}{l}{\textit{Response gating}} \\

        w/o gate SFT\hyperref[tab:gate_response_analysis]{\textsuperscript{*}}
            & 59.68
            & 57.27
            & 56.63
            & 40.55
            & 53.53  \\

        \bottomrule
    \end{tabular}

\end{table}



\begin{figure}[!t]
    \centering
    \includegraphics[width=\columnwidth]{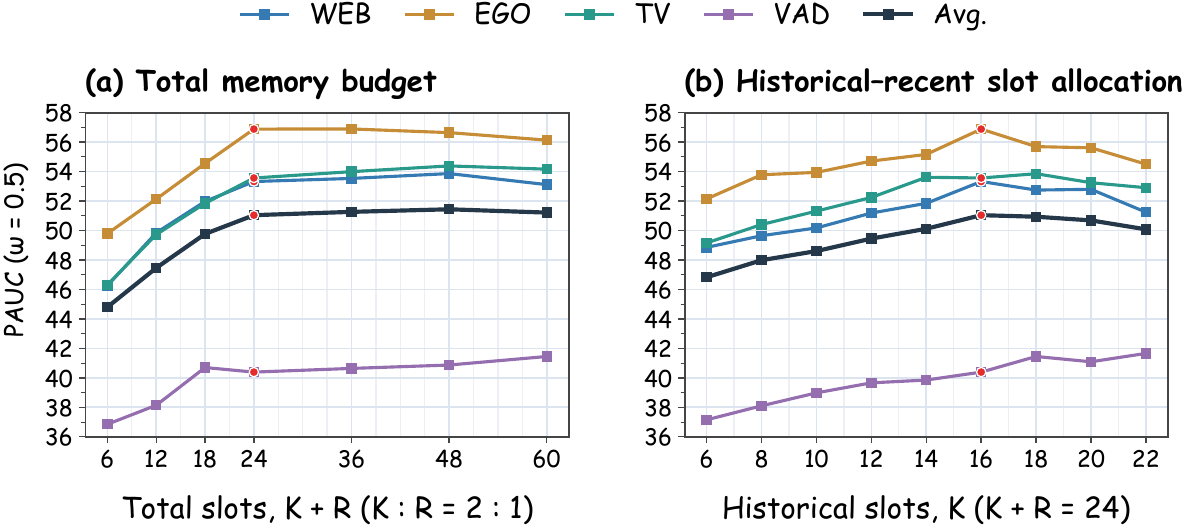}
    \caption{Sensitivity to visual memory capacity and slot allocation on ProactiveVideoQA. Red dots mark the default configuration, $(K,R)=(16,8)$.}
    \label{fig:example3}
\end{figure}

\paragraph{Visual memory ablation.}
We evaluate two visual-memory variants on PVQA at $\omega=0.5$ (Table~\ref{tab:ablation_pvqa}). The \textit{w/o learned compression} variant replaces the learned pair selector with cosine-similarity selection and residual fusion with count-weighted averaging, retaining the same slot capacity. It has an average PAUC of 48.42 versus 51.05 for MERA. Learned compression improves all four subsets. The \textit{w/o compressed history} variant removes the 16-slot historical bank and uses only the eight uncompressed recent slots. This variant obtains 46.22 PAUC, while restoring compressed history adds 4.83 points on average and 9.47 points on EGO. Historical memory supplies evidence beyond the recent observation window, while learned selection and fusion improve how that evidence is retained.

\paragraph{Contribution of gate SFT.}
Without gate SFT, the frozen backbone predicts Yes/No with LoRA disabled. Table~\ref{tab:gate_response_analysis} reports response count (NR), window coverage rate (WCR), text repetition rate (TRR), first-coverage response rate (FCR), and real-time factor (RTF). WCR is the percentage of reference windows with cumulative answer scores above 0 on PVQA's 0--2 scale. TRR measures exact matches to earlier answers to the same question after case, punctuation, and whitespace normalization. FCR counts responses that first cover a previously uncovered window, counting each response once. TRR and FCR are percentages of all responses. RTF is total wall-clock inference time (including video decoding, visual encoding, memory updates, response gating, and answer generation) divided by cumulative video duration. Gate SFT reduces responses by 70.2\%, lowers TRR from 35.96\% to 12.44\%, and raises FCR from 6.30\% to 19.16\%. RTF falls from 0.60 to 0.41, cutting total inference time by 32.8\%. WCR decreases from 75.36\% to 68.28\%, and PAUC from 53.53 to 51.05.


\begin{table}[!t]
    \centering
    \caption{Gate SFT analysis on 1,427 PVQA questions and 3,502 reference windows across four subsets. WCR, TRR, and FCR are percentages.}
    \label{tab:gate_response_analysis}
    \renewcommand{\arraystretch}{1.15}
    \setlength{\tabcolsep}{3pt}
    \small
    \begin{tabularx}{\linewidth}{@{}l*{5}{>{\centering\arraybackslash}X}@{}}
        \toprule
        \textbf{Method}
            & \textbf{NR}
            & \makecell{\textbf{WCR}}
            & \makecell{\textbf{TRR}}
            & \makecell{\textbf{FCR}}
            & \textbf{RTF} \\
        \midrule
        w/o gate SFT & 40751 & 75.36 & 35.96 & 6.30 & 0.60 \\
        \rowcolor[HTML]{FFF2B3}
        \textbf{MERA} & 12126 & 68.28 & 12.44 & 19.16 & 0.41 \\
        \bottomrule
    \end{tabularx}
\end{table}

\begin{table}[!t]
\centering
\caption{Sensitivity to the response-gating interval and number of previous answers on PVQA. Shaded rows mark the default configuration. Red and blue arrows indicate increases and decreases, respectively. WCR, TRR, and FCR are percentages. Their changes are in percentage points.}
\label{tab:gate_sensitivity}
\newcommand{\metricdelta}[3]{\makecell[c]{#1\\[-1pt]{\scriptsize\textcolor{#2}{$#3$}}}}
\newcommand{\inc}[2]{\metricdelta{#1}{red!75!black}{\uparrow #2}}
\newcommand{\dec}[2]{\metricdelta{#1}{blue!70!black}{\downarrow #2}}
\renewcommand{\arraystretch}{1.1}
\setlength{\tabcolsep}{2.5pt}
\footnotesize
\begin{tabularx}{\columnwidth}{@{}l*{6}{>{\centering\arraybackslash}X}@{}}
\toprule
\textbf{Setting} & \textbf{PAUC}$\uparrow$ & \textbf{NR} & \textbf{WCR}$\uparrow$ & \textbf{TRR}$\downarrow$ & \textbf{FCR}$\uparrow$ & \textbf{RTF}$\downarrow$ \\
\midrule
\multicolumn{7}{@{}l}{\textit{(a) Response-gating interval}} \\
\midrule
1\,s & \dec{50.66}{0.39} & \inc{14624}{2498} & \dec{67.89}{0.39} & \inc{17.38}{4.94} & \dec{15.79}{3.37} & \inc{0.66}{0.25} \\
\rowcolor[HTML]{FFF2B3}
2\,s & 51.05 & 12126 & 68.28 & 12.44 & 19.16 & 0.41 \\
4\,s & \dec{47.52}{3.53} & \dec{9640}{2486} & \dec{66.54}{1.74} & \dec{8.75}{3.69} & \inc{23.30}{4.14} & \dec{0.24}{0.17} \\
8\,s & \dec{45.67}{5.38} & \dec{7130}{4996} & \dec{61.09}{7.19} & \dec{6.40}{6.04} & \inc{28.91}{9.75} & \dec{0.16}{0.25} \\
\midrule
\multicolumn{7}{@{}l}{\textit{(b) Number of previous answers}} \\
\midrule
1 & \inc{51.84}{0.79} & \inc{36230}{24104} & \inc{75.96}{7.68} & \inc{32.11}{19.67} & \dec{7.16}{12.00} & \inc{0.62}{0.21} \\
2 & \inc{51.80}{0.75} & \inc{15695}{3569} & \inc{69.88}{1.60} & \inc{15.50}{3.06} & \dec{15.16}{4.00} & \inc{0.52}{0.11} \\
\rowcolor[HTML]{FFF2B3}
4 & 51.05 & 12126 & 68.28 & 12.44 & 19.16 & 0.41 \\
8 & \dec{49.95}{1.10} & \dec{11226}{900} & \dec{67.89}{0.39} & \dec{11.09}{1.35} & \inc{20.53}{1.37} & \dec{0.38}{0.03} \\
\bottomrule
\end{tabularx}
\end{table}

\subsection{Hyperparameter Sensitivity Analysis}
\label{sec:hyperparameters}

\paragraph{Memory capacity and allocation.}


Figure~\ref{fig:example3} examines total memory capacity and the allocation between historical and recent slots. Average PAUC rises to 51.05 with 24 slots and reaches 51.45 with 48 slots, showing diminishing gains from additional capacity. Under a fixed 24-slot budget, the highest average PAUC is achieved at $(K,R)=(16,8)$, balancing historical evidence and recent visual detail.

\paragraph{Response-gating interval.}
We vary the checking interval from 1 to 8 seconds, fixing the first checkpoint at two seconds (Table~\ref{tab:gate_sensitivity}(a)). Two-second checks achieve the highest PAUC of 51.05 and WCR of 68.28\%. Compared with one-second checks, they lower RTF from 0.659 to 0.405 and TRR from 17.38\% to 12.44\%, indicating that denser checking adds cost and repeated responses without improving coverage. Four- and eight-second intervals further reduce response volume and RTF, but PAUC reaches 47.52 and 45.67, respectively. The two-second interval preserves more answering opportunities while avoiding the extra computation of one-second checks.

\paragraph{Number of previous answers.}
We use matching limits of one, two, four, or eight previous answers during gate training and inference, with two-second checks (Table~\ref{tab:gate_sensitivity}(b)). With one previous answer, the gate produces 36,230 responses with a TRR of 32.11\%. Increasing the limit to four reduces NR to 12,126 and TRR to 12.44\%, while raising FCR from 7.16\% to 19.16\%. Using four instead of two answers reduces RTF from 0.52 to 0.41 and TRR by 3.06 percentage points, with PAUC at 51.05 versus 51.80. Eight answers further lower RTF from 0.405 to 0.382, but offer smaller changes in TRR and FCR, with PAUC at 49.95 versus 51.05 for four answers. We retain four previous answers for their combination of answer quality and response efficiency across repeated responses to the same question.

\subsection{Efficiency Analysis}
\label{sec:efficiency}

\begin{figure}[!t]
    \centering
    \includegraphics[width=\columnwidth]{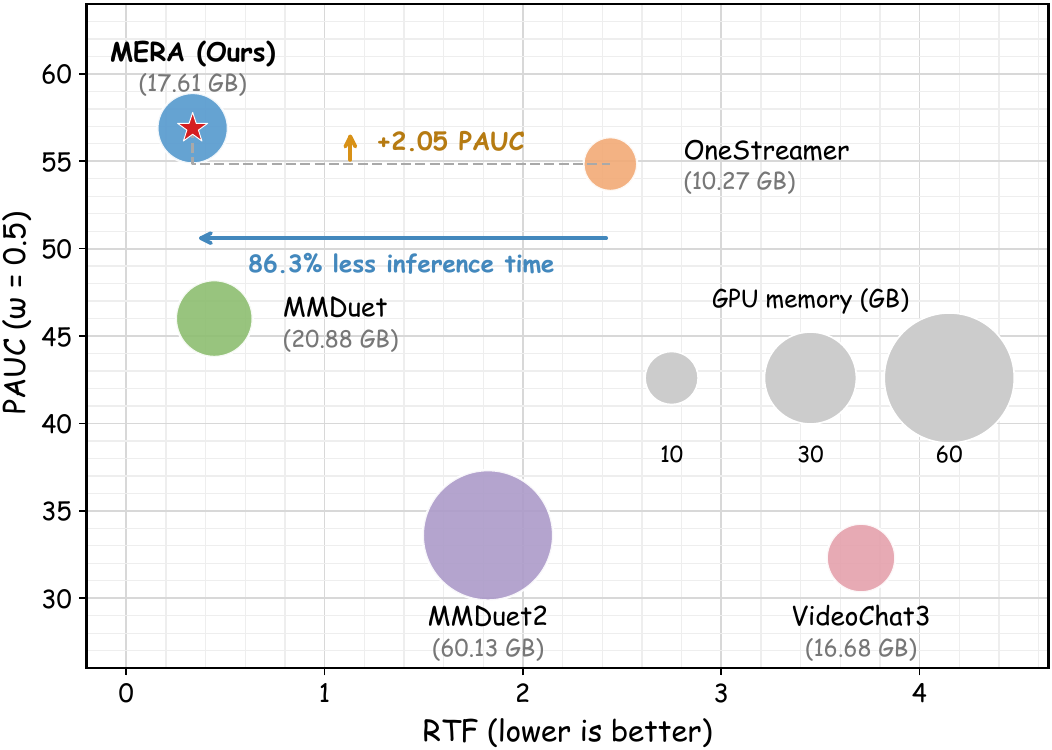}
    \caption{Comparison of PAUC at $\omega=0.5$, RTF, and peak GPU memory usage on a single GPU for proactive video answering models on PVQA EGO. Each bubble is centered at the model's RTF and PAUC, with area proportional to peak GPU memory usage in GB. Lower RTF and higher PAUC are better. The red star marks MERA.}
    \label{fig:efficiency}
\end{figure}

We compare inference efficiency on the EGO subset of PVQA using PAUC at $\omega=0.5$, RTF, and GPU memory usage (Figure~\ref{fig:efficiency}). MERA achieves the highest PAUC of 56.89 and the lowest RTF of 0.335 among the compared methods. Relative to OneStreamer, it improves PAUC by 2.05 points while reducing inference time by 86.3\%, with RTF decreasing from 2.441 to 0.335. MMDuet is the fastest baseline at an RTF of 0.444. MERA reduces this by 24.5\% and improves PAUC from 46.00 to 56.89.

Peak GPU memory usage on a single GPU is 17.61\,GB for MERA, compared with 20.88\,GB for MMDuet and 60.13\,GB for MMDuet2. Its historical bank and recent queue retain at most 24 visual slots, bounding the visual context supplied to the backbone as the stream grows.

\section{Conclusion}
We presented MERA for proactive video answering with bounded visual memory and a question-conditioned gate. The compressor preserves recent features and learns to compress historical evidence through answer-supervised pair selection and residual fusion. The gate uses the question, visual evidence, and timestamped answer history to decide when to respond again. MERA achieves an average PAUC of 51.05 on ProactiveVideoQA and a FAR score of 58.24 on OVO-Bench's Forward Active Responding tasks. Ablations show that learned compression and historical memory improve PAUC. Gate adaptation reduces generated responses by 70.2\% and total inference time by 32.8\% relative to the unadapted gate.

\section*{LLM Usage Statement}

We used OpenAI GPT-6.1 to edit wording and organization throughout the manuscript, assist with code review and revisions, check technical descriptions against the implementation, and prepare plotting scripts for the memory sensitivity and inference efficiency analyses. These scripts visualize measured experimental results. GPT-6.1 was not used to generate experimental data, annotations, or numerical results. We verified the AI-assisted text, technical details, code changes, plots, and reported values, made all final decisions about the paper, and take full responsibility for the submitted work.

{
    \small
    \bibliographystyle{ieeenat_fullname}
    \bibliography{main}

@String(CVPR= {IEEE Conf. Comput. Vis. Pattern Recog.})

@String(ICCV= {Int. Conf. Comput. Vis.})

@String(ICASSP=	{ICASSP})

@String(CVPR  = {CVPR})

@String(ICCV  = {ICCV})

@inproceedings{azad2026streamready,
  title={{Streamready: Learning what to answer and when in long streaming videos}},
  author={Azad, Shehreen and Vineet, Vibhav and Rawat, Yogesh S},
  booktitle={Proceedings of the IEEE/CVF Conference on Computer Vision and Pattern Recognition},
  pages={40494--40504},
  year={2026}
}

@article{bai2025qwen3,
  title={Qwen3-vl technical report},
  author={Bai, Shuai and Cai, Yuxuan and Chen, Ruizhe and Chen, Keqin and Chen, Xionghui and Cheng, Zesen and Deng, Lianghao and Ding, Wei and Gao, Chang and Ge, Chunjiang and others},
  journal={arXiv preprint arXiv:2511.21631},
  year={2025}
}

@article{bandyopadhyay2025yeti,
  title={Yeti (yet to intervene) proactive interventions by multimodal ai agents in augmented reality tasks},
  author={Bandyopadhyay, Saptarashmi and Bahirwani, Vikas and Aggarwal, Lavisha and Guda, Bhanu and Li, Lin and Colaco, Andrea},
  journal={arXiv preprint arXiv:2501.09355},
  year={2025}
}

@article{ben2026have,
  title={Have I Seen Enough? Frozen Video-Language Models Encode Evidence Readiness},
  author={Ben-Ami, Dan and Cohen, Kobi and Baskin, Chaim},
  journal={arXiv preprint arXiv:2610.08560},
  year={2026}
}

@inproceedings{bhattacharyya2025can,
  title={Can Multi-Modal LLMs Provide Live Step-by-Step Task Guidance?},
  author={Bhattacharyya, Apratim and Xu, Bicheng and Haresh, Sanjay and Pourreza, Reza and Liu, Litian and Panchal, Sunny and Madan, Pulkit and Sigal, Leonid and Memisevic, Roland},
  booktitle={Advances in Neural Information Processing Systems},
  volume={38},
  year={2025},
}

@inproceedings{chen2024videollm,
  title={{Videollm-online: Online video large language model for streaming video}},
  author={Chen, Joya and Lv, Zhaoyang and Wu, Shiwei and Lin, Kevin Qinghong and Song, Chenan and Gao, Difei and Liu, Jia-Wei and Gao, Ziteng and Mao, Dongxing and Shou, Mike Zheng},
  booktitle={2024 IEEE/CVF Conference on Computer Vision and Pattern Recognition (CVPR)},
  pages={18407--18418},
  year={2024},
}

@inproceedings{ding2025streammind,
  title={Streammind: Unlocking full frame rate streaming video dialogue through event-gated cognition},
  author={Ding, Xin and Wu, Hao and Yang, Yifan and Jiang, Shiqi and Zhang, Qianxi and Bai, Donglin and Chen, Zhibo and Cao, Ting},
  booktitle={2025 IEEE/CVF International Conference on Computer Vision (ICCV)},
  pages={13448--13459},
  year={2025},
}

@article{du2026liveprobench,
  title={LiveProBench: Can Streaming Video Models Really Interact Like Humans?},
  author={Du, Kaixuan and Wan, Xin and Zhang, Hang and Cao, Meng and Guan, Dai and Chen, Ming and Wang, YuKun},
  journal={arXiv preprint arXiv:2609.12658},
  year={2026}
}

@inproceedings{fu2025vispeak,
  title={Vispeak: Visual instruction feedback in streaming videos},
  author={Fu, Shenghao and Yang, Qize and Li, Yuan-Ming and Peng, Yi-Xing and Lin, Kun-Yu and Wei, Xihan and Hu, Jian-Fang and Xie, Xiaohua and Zheng, Wei-Shi},
  booktitle={2025 IEEE/CVF International Conference on Computer Vision (ICCV)},
  pages={21778--21788},
  year={2025},
}

@inproceedings{guan2026video,
  title={Video streaming thinking: Videollms can watch and think simultaneously},
  author={Guan, Yiran and Yin, Liang and Liang, Dingkang and Ju, Jianzhong and Luo, Zhenbo and Luan, Jian and Liu, Yuliang and Bai, Xiang},
  booktitle={European Conference on Computer Vision},
  pages={80--99},
  year={2026},
}

@inproceedings{he2024ma,
  title={Ma-lmm: Memory-augmented large multimodal model for long-term video understanding},
  author={He, Bo and Li, Hengduo and Jang, Young Kyun and Jia, Menglin and Cao, Xuefei and Shah, Ashish and Shrivastava, Abhinav and Lim, Ser-Nam},
  booktitle={2024 IEEE/CVF Conference on Computer Vision and Pattern Recognition (CVPR)},
  pages={13504--13514},
  year={2024},
}

@inproceedings{hu2022lora,
  title={LoRA: Low-Rank Adaptation of Large Language Models},
  author={Hu, Edward J and Shen, Yelong and Wallis, Phillip and Allen-Zhu, Zeyuan and Li, Yuanzhi and Wang, Shean and Wang, Lu and Chen, Weizhu},
  booktitle={International Conference on Learning Representations},
  year={2022},
}

@inproceedings{huang2024egoexolearn,
  title={Egoexolearn: A dataset for bridging asynchronous ego-and exo-centric view of procedural activities in real world},
  author={Huang, Yifei and Chen, Guo and Xu, Jilan and Zhang, Mingfang and Yang, Lijin and Pei, Baoqi and Zhang, Hongjie and Dong, Lu and Wang, Yali and Wang, Limin and others},
  booktitle={2024 IEEE/CVF Conference on Computer Vision and Pattern Recognition (CVPR)},
  pages={22072--22086},
  year={2024},
}

@inproceedings{kim2026stride,
  title={Stride: When to speak meets sequence denoising for streaming video understanding},
  author={Kim, Junho and Lee, Hosu and Rehg, James M. and Kim, Minsu and Ro, Yong Man},
  booktitle={European Conference on Computer Vision},
  pages={38--56},
  year={2026},
}

@article{li2026videochat3,
  title={VideoChat3: Fully Open Video MLLM for Efficient and Generalist Video Understanding},
  author={Li, Xinhao and Zhu, Yuhan and Zeng, Xiangyu and Dong, Yuhao and Wu, Haoning and Zhang, Zhiqiu and Yang, Yuandong and Ma, Changlian and Zhang, Qingyu and Shi, Yansong and others},
  journal={arXiv preprint arXiv:2607.14935},
  year={2026}
}

@inproceedings{lin2026streamingbench,
  title={Streamingbench: Assessing the gap for mllms to achieve streaming video understanding},
  author={Lin, Junming and Fang, Zheng and Chen, Chi and Cheng, Haoxuan and Wan, Zihao and Luo, Fuwen and Wang, Ziyue and Li, Peng and Liu, Yang and Sun, Maosong},
  booktitle={ICASSP 2026-2026 IEEE International Conference on Acoustics, Speech and Signal Processing (ICASSP)},
  pages={12147--12151},
  year={2026},
}

@article{liu2026efficient,
  title={An Efficient Streaming Video Understanding Framework with Agentic Control},
  author={Liu, Jinming and Huang, Jianguo and Jia, Zhaoyang and Li, Jiahao and Zhang, Xiaoyi and Guo, Zongyu and Li, Bin and Zeng, Wenjun and Lu, Yan and Jin, Xin},
  journal={arXiv preprint arXiv:2605.17921},
  year={2026}
}

@article{lu2026aura,
  title={Aura: Always-on understanding and real-time assistance via video streams},
  author={Lu, Xudong and Bo, Yang and Chen, Jinpeng and Li, Shuhan and Guo, Xintong and Guan, Huankang and Liu, Fang and Xu, Dunyuan and Sun, Peiwen and Sun, Heyang and others},
  journal={arXiv preprint arXiv:2604.04184},
  year={2026}
}

@article{neupane2026foresight,
  title={Foresight: planning future perception in streaming VLMs without retraining},
  author={Neupane, Ashok Prasad and Bartaula, Dipan and Belbase, Ankit and Adhikari, Saugat and Ghimire, Samip and Poudel, Saroj and Bhattarai, Binod and Paudel, Danda Pani},
  journal={arXiv preprint arXiv:2610.03123},
  year={2026}
}

@inproceedings{niu2025ovo,
  title={Ovo-bench: How far is your video-llms from real-world online video understanding?},
  author={Niu, Junbo and Li, Yifei and Miao, Ziyang and Ge, Chunjiang and Zhou, Yuanhang and He, Qihao and Dong, Xiaoyi and Duan, Haodong and Ding, Shuangrui and Qian, Rui and others},
  booktitle={2025 IEEE/CVF Conference on Computer Vision and Pattern Recognition (CVPR)},
  pages={18902--18913},
  year={2025},
}

@inproceedings{qian2025dispider,
  title={Dispider: Enabling video llms with active real-time interaction via disentangled perception, decision, and reaction},
  author={Qian, Rui and Ding, Shuangrui and Dong, Xiaoyi and Zhang, Pan and Zang, Yuhang and Cao, Yuhang and Lin, Dahua and Wang, Jiaqi},
  booktitle={2025 IEEE/CVF Conference on Computer Vision and Pattern Recognition (CVPR)},
  pages={24045--24055},
  year={2025},
}

@inproceedings{shi2026river,
  title={RIVER: A Real-Time Interaction Benchmark for Video LLMs},
  author={Shi, Yansong and Zhao, Qingsong and Jiang, Tianxiang and Zeng, Xiangyu and Wang, Yi and Wang, Limin},
  booktitle={International Conference on Learning Representations},
  year={2026},
}

@article{tang2026streamingeval,
  title={StreamingEval: A Unified Evaluation Protocol towards Realistic Streaming Video Understanding},
  author={Tang, Guowei and Qian, Tianwen and Zheng, Huanran and Wang, Yifei and Wang, Xiaoling},
  journal={arXiv preprint arXiv:2603.21493},
  year={2026}
}

@inproceedings{wang2026streambridge,
  title={StreamBridge: Turning Your Offline Video Large Language Model into a Proactive Streaming Assistant},
  author={Wang, Haibo and Feng, Bo and Lai, Zhengfeng and Xu, Mingze and Li, Shiyu and Ge, Weifeng and Dehghan, Afshin and Cao, Meng and Huang, Ping},
  booktitle={Advances in Neural Information Processing Systems},
  year={2025}
}

@article{wang2026moss,
  title={Moss-vl technical report},
  author={Wang, Pengyu and Tan, Chenkun and Zhou, Shaojun and Zhou, Qirui and Chen, Yanxin and He, Xingyang and Zeng, Huazheng and Cheng, Jijun and Wang, Chenghao and Qian, Xiaomeng and others},
  journal={arXiv preprint arXiv:2608.15045},
  year={2026}
}

@inproceedings{wang2025videollm,
  title={VideoLLM Knows When to Speak: Enhancing Time-Sensitive Video Comprehension with Video-Text Duet Interaction Format.},
  author={Wang, Yueqian and Meng, Xiaojun and Wang, Yuxuan and Liang, Jianxin and Wei, Jiansheng and Zhang, Huishuai and Zhao, Dongyan},
  booktitle={EMNLP (Findings)},
  pages={6338--6359},
  year={2025}
}

@article{wang2025proactivevideoqa,
  title={Proactivevideoqa: A comprehensive benchmark evaluating proactive interactions in video large language models},
  author={Wang, Yueqian and Meng, Xiaojun and Wang, Yifan and Zhang, Huishuai and Zhao, Dongyan},
  journal={arXiv preprint arXiv:2507.09313},
  year={2025}
}

@inproceedings{wang2026mmduet2,
  title={Mmduet2: Enhancing proactive interaction of video mllms with multi-turn reinforcement learning},
  author={Wang, Yueqian and Liu, Songxiang and Wang, Disong and Xu, Nuo and Wan, Guanglu and Zhang, Huishuai and Zhao, Dongyan},
  booktitle={International Conference on Learning Representations},
  volume={2026},
  pages={23257--23270},
  year={2026}
}

@article{xie2026streamov,
  title={StreamOV: Streaming Omni-Video Understanding via Evidence-Guided Memory and Response Triggering},
  author={Xie, Ming and Huang, Zizheng and Tan, Xudong and Wang, Chao and Zeng, Xiangyu and Wu, Wenxiao and Chen, Tao and Wang, Limin and Fu, Yanwei},
  journal={arXiv preprint arXiv:2605.25621},
  year={2026}
}

@article{yang2026livestarpro,
  title={LiveStarPro: Proactive Streaming Video Understanding with Hierarchical Memory for Long-Horizon Streams},
  author={Yang, Zhenyu and Zhang, Kairui and Wang, Bing and Qian, Shengsheng and Xu, Changsheng},
  journal={arXiv preprint arXiv:2606.17798},
  year={2026}
}

@inproceedings{yao2025timechat,
  title={Timechat-online: 80\% visual tokens are naturally redundant in streaming videos},
  author={Yao, Linli and Li, Yicheng and Wei, Yuancheng and Li, Lei and Ren, Shuhuai and Liu, Yuanxin and Ouyang, Kun and Wang, Lean and Li, Shicheng and Li, Sida and others},
  booktitle={Proceedings of the 33rd ACM International Conference on Multimedia},
  pages={10807--10816},
  year={2025}
}

@article{yu2025temporally,
  title={Temporally-Grounded Language Generation: A Benchmark for Real-Time Vision-Language Models},
  author={Yu, Keunwoo Peter and Chai, Joyce},
  journal={arXiv preprint arXiv:2505.11326},
  year={2025}
}

@inproceedings{zeng2026streamforest,
  title={StreamForest: Efficient Online Video Understanding with Persistent Event Memory},
  author={Zeng, Xiangyu and Qiu, Kefan and Zhang, Qingyu and Li, Xinhao and Wang, Jing and Li, Jiaxin and Yan, Ziang and Tian, Kun and Tian, Meng and Zhao, Xinhai and Wang, Yi and Wang, Limin},
  booktitle={Advances in Neural Information Processing Systems},
  year={2025},
  volume={38},
}

@article{zeng2026onestreamer,
  title={OneStreamer: Unifying Perception, Memory, and Proactive Response in Streaming Video Interaction},
  author={Zeng, Xiangyu and Yang, Yuandong and Zhang, Zhiqiu and Zhu, Yuhan and Li, Xinhao and Si, Qingyi and Yao, Dingyu and Ma, Changlian and Chen, Haoran and Chen, Xinyu and others},
  journal={arXiv preprint arXiv:2610.01762},
  year={2026}
}

@article{zhang2025avila,
  title={Avila: Asynchronous vision-language agent for streaming multimodal data interaction},
  author={Zhang, Gengyuan and Hannan, Tanveer and Kleiner, Hermine and Aydemir, Beste and Xie, Xinyu and Lan, Jian and Seidl, Thomas and Tresp, Volker and Gu, Jindong},
  journal={arXiv preprint arXiv:2506.18472},
  year={2025}
}

@inproceedings{zhang2025flash,
  title={Flash-vstream: Efficient real-time understanding for long video streams},
  author={Zhang, Haoji and Wang, Yiqin and Tang, Yansong and Liu, Yong and Feng, Jiashi and Jin, Xiaojie},
  booktitle={2025 IEEE/CVF International Conference on Computer Vision (ICCV)},
  pages={21059--21069},
  year={2025},
}

@inproceedings{zheng2026garde,
  title={Em-garde: A propose-match framework for proactive streaming video understanding},
  author={Zheng, Yikai and Ding, Xin and Yang, Yifan and Jiang, Shiqi and Wu, Hao and Zhang, Qianxi and Wang, Weijun and Cao, Ting and Liu, Yunxin},
  booktitle={European Conference on Computer Vision},
  pages={504--521},
  year={2026},
}

@inproceedings{di2024grounded,
  title={Grounded question-answering in long egocentric videos},
  author={Di, Shangzhe and Xie, Weidi},
  booktitle={2024 IEEE/CVF Conference on Computer Vision and Pattern Recognition (CVPR)},
  pages={12934--12943},
  year={2024},
  organization={IEEE}
}

@article{zhang2024llava,
  title={Llava-video: Video instruction tuning with synthetic data},
  author={Zhang, Yuanhan and Wu, Jinming and Li, Wei and Li, Bo and Ma, Zejun and Liu, Ziwei and Li, Chunyuan},
  journal={arXiv preprint arXiv:2410.02713},
  year={2024}
}

@inproceedings{lei2018tvqa,
  title={Tvqa: Localized, compositional video question answering},
  author={Lei, Jie and Yu, Licheng and Bansal, Mohit and Berg, Tamara},
  booktitle={Proceedings of the 2018 conference on empirical methods in natural language processing},
  pages={1369--1379},
  year={2018}
}

@inproceedings{ye2024dual,
  title={Dual-path Collaborative Generation Network for Emotional Video Captioning},
  author={Ye, Cheng and Chen, Weidong and Li, Jingyu and Zhang, Lei and Mao, Zhendong},
  booktitle={Proceedings of the 32nd ACM International Conference on Multimedia},
  pages={496--505},
  year={2024},
  doi={10.1145/3664647.3681603}
}

@article{ye2025improving,
  title={Improving Video Summarization by Exploring the Coherence Between Corresponding Captions},
  author={Ye, Cheng and Chen, Weidong and Hu, Bo and Zhang, Lei and Zhang, Yongdong and Mao, Zhendong},
  journal={IEEE Transactions on Image Processing},
  volume={34},
  pages={5369--5384},
  year={2025},
  doi={10.1109/TIP.2025.3598709}
}

@inproceedings{ye2025multi,
  title={Multi-round Mutual Emotion-Cause Pair Extraction for Emotion-Attributed Video Captioning},
  author={Ye, Cheng and Chen, Weidong and Song, Peipei and Liu, Xinyan and Zhang, Lei and Mao, Zhendong},
  booktitle={Proceedings of the 33rd ACM International Conference on Multimedia},
  pages={3320--3329},
  year={2025},
  doi={10.1145/3746027.3755048}
}

@article{chen2026subjective,
  title={Subjective-Objective Emotion-Correlated Generation Network for Subjective Video Captioning},
  author={Chen, Weidong and Ye, Cheng and Song, Peipei and Zhang, Lei and Zhang, Yongdong and Mao, Zhendong},
  journal={IEEE Transactions on Image Processing},
  volume={35},
  pages={540--555},
  year={2026},
  doi={10.1109/TIP.2025.3649363}
}

@article{deng2026htt,
  title={{HTT-Net}: Hierarchical Text-guided Transition Modeling for Surgical Video Phase Recognition},
  author={Deng, Kunjie and Zhang, Jinghui and Chen, Weidong and Li, Ganbin and Lyu, Xiangjun and Mao, Zhendong and Yang, Yingchi},
  journal={IEEE Transactions on Multimedia},
  year={2027}
}

@inproceedings{meng2026foveatree,
  title={{FoveaTree}: Information-Density Trees for Query-Guided Visual Token Pruning in Video Large Language Models},
  author={Meng, Zihan and Chen, Weidong and Hong, Dexiang and Liu, Xinyan and Mao, Zhendong},
  booktitle={The Fifteenth International Conference on Learning Representations},
  year={2027}
}
}

\clearpage
\setcounter{page}{1}
\maketitlesupplementary
\setcounter{section}{0}
\renewcommand{\thesection}{\Alph{section}}
\setcounter{table}{0}
\renewcommand{\thetable}{S\arabic{table}}
\setcounter{figure}{0}
\renewcommand{\thefigure}{S\arabic{figure}}
\setcounter{equation}{0}
\renewcommand{\theequation}{S\arabic{equation}}

\newenvironment{suppprompt}{%
\begin{list}{}{\setlength{\leftmargin}{8pt}\setlength{\rightmargin}{8pt}%
\setlength{\topsep}{4pt}\setlength{\parsep}{3pt}}%
\item\relax\footnotesize\ttfamily\raggedright
}{\end{list}}

\section{Prompts and inference}
\label{sec:supp_prompts}

\subsection{Task prompts}

The gate and answer generator share the frozen Qwen3-VL-8B-Instruct backbone. The gate uses the question, visual memory, and timestamped answer history; the generator describes the current event without previous answers.

\paragraph{Gate prompt.}
\begin{suppprompt}
Should you answer the standing question now, given the observed video and the timestamped answers already reported? Reply Yes only when visible evidence supports a useful first answer, an unreported relevant occurrence, a material new fact or state change, or a correction of an earlier error. Reply No when evidence is insufficient or an already reported occurrence simply continues without useful new information. Rephrasing an earlier answer is not new information. The same kind of action genuinely occurring again is a new occurrence and may need Yes. Previous answers can be wrong; check them against the video. An empty answer history does not by itself justify Yes. Only reply Yes or No.

Question: \{question\}

Previous answers:

\{history\}
\end{suppprompt}

\paragraph{Answer prompt.}
Answer generation disables the gate LoRA. Non-empty replies enter the timestamped history for subsequent checks.
\begin{suppprompt}
Answer the standing question about the new relevant event or state now visible in the video. Describe the specific current action, people, objects or change in one or two concise sentences. Another occurrence of a previously described action should be reported again. An earlier broad summary does not replace a later specific event. Correct earlier errors when supported. Use only observed evidence and do not guess.

Question: \{question\}
\end{suppprompt}

\paragraph{Input context.}
Both prompts follow the visual memory, with historical slots before recent ones. The context specifies the current time, historical source intervals, and recent timestamps. For TV samples, both task prompts include subtitles observed up to the checkpoint and identify them as an evidence source.

\subsection{Streaming inference}
\label{sec:supp_streaming}

Table~\ref{tab:supp_streaming} summarizes PVQA inference. Memory is updated at every checkpoint, even without a response. The gate uses the latest four generated answers, each truncated to 96 tokens and formatted as \texttt{12.0s: <answer>}. Empty history is written as \texttt{(none)}.

\begin{table}[t]
\centering
\caption{PVQA streaming inference for one standing question ($K=16$, $R=8$, and $\tau=0.5$).}
\label{tab:supp_streaming}
\small
\begin{tabular}{@{}r@{\hspace{6pt}}>{\raggedright\arraybackslash}p{\dimexpr\columnwidth-12pt\relax}@{}}
\toprule
1 & Initialize an empty recent queue, historical bank, and answer history. \\
2 & At each checkpoint, decode and encode newly arrived frames at 2 fps. \\
3 & Append new blocks to the recent queue; move overflow to the historical bank and merge a selected adjacent pair if it exceeds $K$ slots. \\
4 & Pack visual memory with the question, subtitles observed so far (when available), and the latest four timestamped answers for the gate. \\
5 & Enable gate LoRA and normalize the \texttt{Yes}/\texttt{No} logits. If the \texttt{Yes} probability is below $\tau$, advance to the next checkpoint. \\
6 & Disable LoRA and generate from visual memory, the question, and observed subtitles, without answer history. \\
7 & Emit non-empty answers and append them to the timestamped history. Repeat until the video ends. \\
\bottomrule
\end{tabular}
\end{table}

PVQA checks run every 2 seconds from 2 seconds, with a final check at the video end when needed. One forward pass produces the two decision logits. Answers use greedy decoding with at most 96 new tokens.

\section{Training and evaluation}
\label{sec:supp_implementation}

\subsection{Memory compressor}

Main features and all three DeepStack levels have dimension 4,096. For each adjacent pair, layer-normalized main features share a linear projection to 32 dimensions. The pair descriptor concatenates both projections, their difference, two log coverage counts, and two source durations transformed by $\log(1+s)$, giving $3\times32+4=100$ dimensions.

The selector and fusion heads are separate $100\rightarrow64\rightarrow1$ MLPs with SiLU hidden activations and the shared projection. Zero-initialized output layers start selection from cosine similarity and fusion from count-weighted averaging. Pairs and fusion weights from the main features are shared across DeepStack levels.

\paragraph{Straight-through pair selection.}
For adjacent-pair scores $\gamma_{i,p}$ at spatial position $p$, let $u_{i,p}=\operatorname{softmax}_i(\gamma_{i,p})$ and let $v_{i,p}$ be the one-hot vector selecting the maximum score. During training, the selection weight is
\begin{equation}
    \widehat{v}_{i,p}=v_{i,p}+u_{i,p}-\operatorname{sg}(u_{i,p}),
\end{equation}
where $\operatorname{sg}(\cdot)$ stops gradients and the softmax temperature is 1. The forward merge, coverage counts, and source intervals follow the discrete choice; gradients through $u_{i,p}$ train the selector. Inference uses the hard maximum.

\paragraph{Memory updates.}
Source intervals and coverage counts are tracked per spatial position, allowing different pair selections. Merges sum counts and retain the earliest start and latest end; each slot is labeled with the enclosing interval across positions. Training replays the observed prefix and backpropagates through the final 32 temporal blocks of recursive updates.

\subsection{Gate training}

Rank-8 LoRA with \texttt{lora\_alpha=16} and zero dropout adapts the language model's self-attention query and value projections. The visual encoder, backbone, and compressor remain frozen. LoRA is enabled for gating and disabled for answer generation.

Gate training uses 400 AdamW steps at $2\times10^{-6}$, with weights $0.2$, $0.2$, and $0.6$ for \texttt{first\_event}, \texttt{next\_event}, and \texttt{wait}. Waiting states cover observations before or after reports and ongoing events needing no further response. Inference uses model-generated answer history.

\subsection{PVQA scoring}

We use the official PVQA scoring prompt and PAUC implementation with GPT-4.1. Within each reference response window, distinct predicted answers are concatenated chronologically and compared with the reference. Ratings of mostly covered (3), partially covered (2), and incorrect (1) map to $2$, $1$, and $0$ for PAUC.

PAUC uses timestamped cumulative scores with \texttt{max\_score=2}, \texttt{start\_score=0.5}, and $\omega\in\{0,0.5,1\}$. Unscored windows receive $0.5/2=0.25$. Scores average over reference windows within each subset, then equally across the four subsets. The judge's system prompt follows; its user input supplies \texttt{Question}, \texttt{Ground Truth Answer}, and \texttt{Predicted Answer} (the accumulated replies).
\begin{suppprompt}
You are an evaluator for a video question answering system. Your task is to rate the whether the predicted answer covers the key points of the ground truth answer. Use the following scale to assign a score:

- 3: Mostly covered; the predicted answer covers all key information in the ground truth answer, though it may have minor inaccuracies or rephrases.

- 2: Partially covered; the predicted answer has some correct information, but also contains significant inaccuracies or missing key points.

- 1: Incorrect; the predicted answer may be related to the ground truth answer, but most of the information is missing, or the predicted answer is not relevant to the question or in very poor quality.Output the score only, do not add more explanations.
\end{suppprompt}

\section{Golf-course example}
\label{sec:supp_qualitative}

\begin{figure*}[t]
    \centering
    \includegraphics[width=0.72\textwidth,height=0.82\textheight,keepaspectratio]{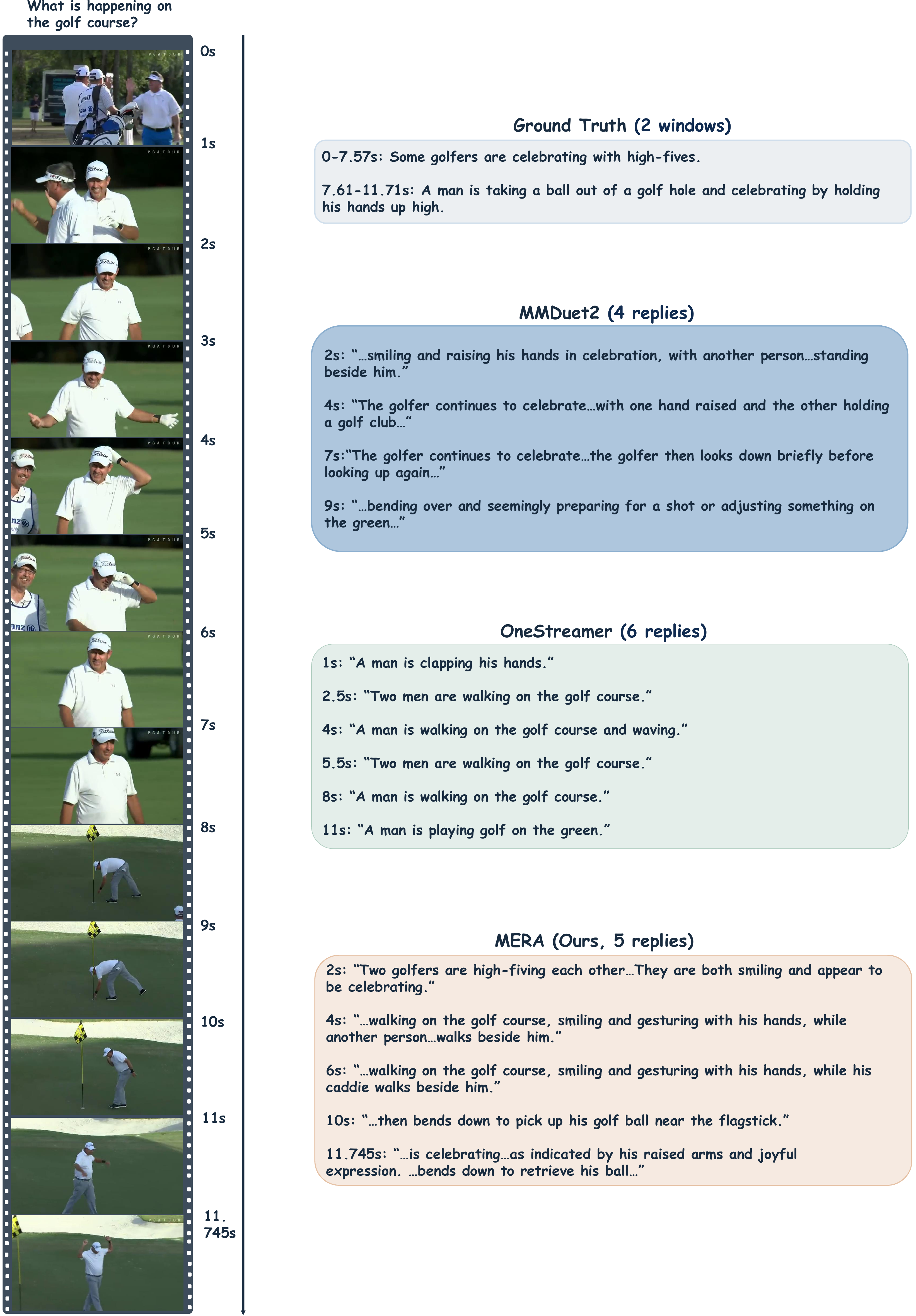}
    \caption{Qualitative comparison on a golf-course video with two annotated events. MMDuet2 produces four replies, OneStreamer six, and MERA five. MERA identifies the initial high-five, reports ball retrieval at 10\,s, and describes the subsequent celebration at the final checkpoint. The figure shows observed frames, response timestamps, and answer excerpts.}
    \label{fig:supp_golf}
\end{figure*}

Figure~\ref{fig:supp_golf} compares responses to the standing question ``What is happening on the golf course?'' The annotated events are golfers celebrating with high-fives at 0--7.57\,s and a golfer retrieving his ball from the hole and raising his arms in celebration at 7.61--11.71\,s. The corresponding response windows extend to 8.57\,s and the video end at 11.745\,s, respectively. MMDuet2, OneStreamer, and MERA produce four, six, and five replies. The activity changes within the same setting, complementing the scene changes in the main paper.

\paragraph{High-five.}
At 2\,s, MERA identifies two golfers high-fiving and celebrating, matching the first annotated event. Its replies at 4\,s and 6\,s describe the golfer walking, smiling, and gesturing with a companion. MMDuet2 also reports celebration at 2\,s and continues describing it at 4\,s and 7\,s, adding details about a raised hand, a golf club, and the golfer looking down. OneStreamer reports clapping at 1\,s, then repeats ``Two men are walking on the golf course'' at 2.5\,s and 5.5\,s. Its intervening reply at 4\,s adds waving. These replies describe movement and gestures but do not name the high-five.

\paragraph{Ball retrieval and celebration.}
In the second phase, the golfer bends down near the flagstick. MMDuet2's 9\,s reply describes him as possibly preparing for a shot or adjusting something on the green. OneStreamer reports walking at 8\,s and playing golf at 11\,s, without identifying the ball retrieval. MERA reports at 10\,s that the golfer bends down to pick up his ball near the flagstick. The ball and its location specify the purpose of the bending action, which the other replies leave uncertain. At the final checkpoint of 11.745\,s, MERA describes the golfer's raised arms and joyful expression and mentions retrieving the ball. Its answers thus cover the initial interaction and the later retrieval and celebration. OneStreamer's final reply, ``A man is playing golf on the green,'' remains a broad description of the activity.

\end{document}